\newcommand{\Authors}{Zhangye Lin, Hao Xu, Pengcheng Xu}
\newcommand{\AtomicScore}{98.33}
\newcommand{\SeenScore}{97.00}
\newcommand{\UnseenScore}{96.00}
\newcommand{\CasaScore}{97.16}
\newcommand{\SystemName}{EmbodiMind}
\newcommand{\PaperSubtitle}{Advancing Physical Intelligence with Dense Learning through Bidirectional Self-Improvement}
\newcommand{\PaperTitle}{\SystemName: \PaperSubtitle}

\documentclass[11pt,letterpaper]{article}
\usepackage[T1]{fontenc}
\usepackage{tgtermes}
\usepackage[scale=.91]{tgheros}
\usepackage{graphicx,xcolor}
\definecolor{ink}{HTML}{142F46}
\definecolor{slate}{HTML}{425E72}
\definecolor{mist}{HTML}{DAE6ED}
\definecolor{jade}{HTML}{007969}
\definecolor{blue}{HTML}{2059A1}
\usepackage[letterpaper,textwidth=6.75in,textheight=9.2in,top=.89in,
            headheight=14pt,headsep=16pt,footskip=26pt]{geometry}
\usepackage{microtype,booktabs,tabularx,enumitem}
\usepackage{titlesec,fancyhdr,caption}
\usepackage[numbers,sort&compress]{natbib}
\usepackage{xurl}
\usepackage[colorlinks,allcolors=blue,pdfencoding=auto,
            pdftitle={\PaperTitle},pdfauthor={\Authors}]{hyperref}
\fancypagestyle{opening}{\fancyhf{}%
  \fancyfoot[C]{\sffamily\footnotesize\color{slate}\thepage}}
\titleformat{\section}{\color{ink}\sffamily\bfseries\fontsize{14}{17}\selectfont}
  {\textcolor{jade}{\thesection}}{.65em}{}
\titleformat{\subsection}{\color{ink}\sffamily\bfseries\fontsize{11.6}{14}\selectfont}
  {\textcolor{jade}{\thesubsection}}{.65em}{}
\titlespacing*{\section}{0pt}{12pt plus 2pt minus 2pt}{6pt}
\titlespacing*{\subsection}{0pt}{11pt plus 2pt minus 2pt}{5pt}
\newcommand{\topic}[1]{\textbf{\color{ink}#1}\enspace}
\newcommand{\figref}[1]{Figure~\ref{fig:#1}}
\newcommand{\system}{\mbox{\SystemName}}
\newcommand{\signal}{Dense~Signal}

\title{\PaperTitle}
\author{\Authors}
\date{}
\makeatletter
\renewcommand{\@maketitle}{%
  \begin{center}
  \vspace*{-11pt}
  {\color{ink}\sffamily\bfseries\fontsize{17.5}{24}\selectfont
   \textcolor{jade}{\SystemName:} Advancing Physical Intelligence\\
   with Dense Learning through Bidirectional Self-Improvement\par}
  \vspace{14.5pt}
  {\large\bfseries\@author\par}
  \end{center}%
}
\makeatother

\begin{document}
\maketitle
\thispagestyle{opening}
\vspace{1pt}
\begin{abstract}
\noindent
Demonstrations in the RoboCasa365 kitchen benchmark show how people
perform tasks but often leave the criteria for judging each step implicit.
We introduce \textbf{\system},
a framework for \emph{embodied dense learning} built on Bidirectional
Self-Improvement (BSI). Robots learn these criteria from video, use them
to improve their actions, and refine them through practice.
We use a vision-language model to analyze kitchen demonstrations
and construct a \emph{\signal} that links each decision to
physical constraints, task progress, and outcomes. The signal pinpoints
where a change in perception, planning, or control would improve execution.
In turn, the agent's interactions in simulation expose
new criteria for judging progress. These criteria guide the agent's next actions
and reveal new lessons in previously observed work.
\system{} achieves \CasaScore\% success across 2,500 episodes on the 50 tasks
of RoboCasa365, including \UnseenScore\% on the 16 held-out composite tasks.
\end{abstract}

\begin{figure}[!ht]
\noindent\includegraphics[width=\linewidth]{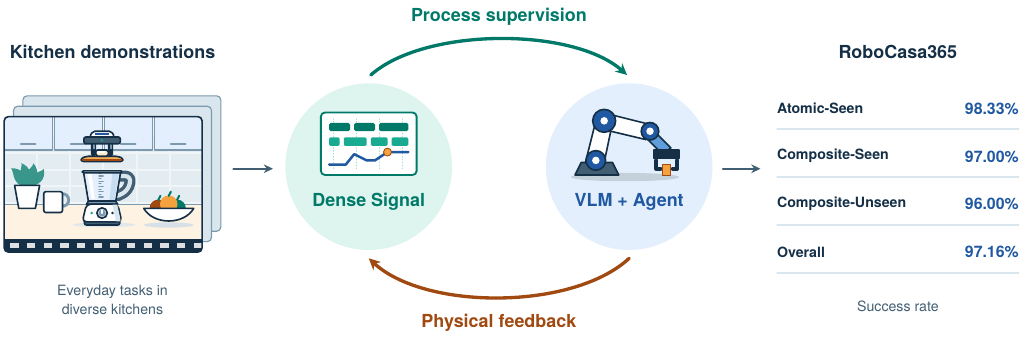}
\caption{\textbf{The two directions of improvement.} Kitchen demonstrations supply the initial
evidence for judging task progress. The Dense Signal guides the agent's decisions.
As the agent reaches new situations, physical outcomes teach the system which
distinctions its supervision should capture.}
\label{fig:overview}
\end{figure}

\section{Introduction}
Kitchen demonstrations give robots many examples of the same operation
to learn from. Even when the goal stays the same, people adapt their
actions to subtle changes in the position of a utensil or the fit of
a lid. Comparing these demonstrations can reveal the cues that lead
an expert to change course.

Consider two demonstrations of closing a blender (\figref{cover}(a)).
In one, the lid is centered over the opening and goes straight down.
In the other, the demonstrator shifts the lid sideways before lowering
it. Both lids fit securely. The same adjustment that centers the second
lid would push the first one out of alignment.

\clearpage
A final success label gives a robot little guidance on when to intervene.
Imitating the entire second demonstration risks reproducing the initial
error. Keeping only flawless demonstrations would exclude the expert
recovery. Kitchen activities vary widely in their objects, layouts,
and sequences of actions~\cite{epic,casaoriginal}. Linking
each decision to its consequences lets a robot learn both prevention
and recovery from the same recording.

Robots can learn to track task progress from video~\cite{xirl,vip}.
Turning kitchen demonstrations into reliable
supervision also requires identifying which decisions shape the outcome.
A motion that recurs across demonstrations may simply reflect a demonstrator's
personal habit, while a rare intervention can determine whether the entire
task succeeds. The central challenge is for robots to discover these
implicit conditions for success through practice and use them to refine
the criteria for judging future decisions.

We introduce \system{}, a framework for \emph{embodied dense learning}
in which the agent and its supervision improve together (\figref{overview}).
We use a vision-language model (VLM) to analyze kitchen demonstrations,
identify the conditions that prompt people to act, and assess
how their actions affect progress toward the task goal.
The resulting \signal{} lets the agent trace an outcome to the moment when
a different observation, plan, or action could have changed it.

In turn, the agent's experience in simulation improves the \signal{}.
In \figref{cover}(b), the robot keeps its wrist level as it lowers the lid.
A slight offset can still cause the lip of the lid to catch on the rim.
The distinction becomes clear on release, when the lid can tip to one
side. The revised signal directs the agent to check how the lid sits
around the rim before letting go and to realign it if necessary.

In \system{}, BSI is recursive. Each new skill lets the agent explore decisions
further along in a task and discover conditions that matter for success.
These discoveries refine how the system interprets video, measures
progress, and evaluates decisions. As the robot becomes more capable, it
can draw increasingly precise supervision from the same kitchen
experience.

\topic{Contributions.}
\begin{itemize}[leftmargin=1.4em,label=\textcolor{jade}{\small\textbullet},
  itemsep=3pt,topsep=2pt,parsep=0pt]
\item \textbf{Embodied dense learning.} We model how decisions shape outcomes
in kitchen demonstrations, turning human expertise
into dense supervision that transfers across embodiments.
\item \textbf{Bidirectional self-improvement.} The Dense Signal helps the agent
identify which capabilities to improve. The agent's growing experience
refines how the system generates supervision and evaluates progress.
\item \textbf{Generalization to new tasks.} On RoboCasa365, \system{} achieves
\SeenScore\% success on seen composite tasks and \UnseenScore\% on unseen
combinations of skills.
\end{itemize}

\section{Method}
\subsection{Learning from kitchen experience}
A kitchen instruction describes the intended result. A demonstration
shows how a person achieves it under particular physical conditions.
Read together, they give the agent
a goal, a sequence of decisions, and a record of what happened after each
decision. A correction is especially informative because it shows both the
condition that prompted intervention and the change that allowed work to
resume.

The collection as a whole serves a different purpose. Comparing demonstrations
that achieve the same goal with different tools and motions helps identify
the constraints they consistently respect. Comparing nearly identical
actions with different outcomes highlights conditions worth checking
before acting. These comparisons give the robot a way to translate human
expertise into decisions it can make with its own sensors and actuators.

\clearpage
\subsection{Dense Signal}
\begin{figure}[!ht]
\vspace*{6pt}
\noindent\includegraphics[width=\linewidth]{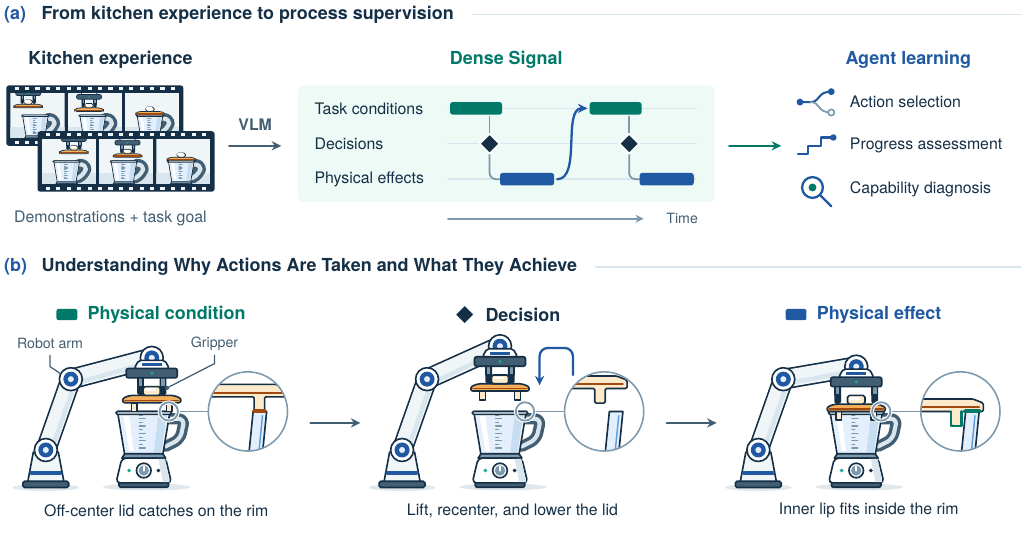}
\caption{\textbf{Dense supervision from kitchen demonstrations.}
(a) Each decision (diamond) can shape the conditions for the next.
(b)~The robot lifts and recenters a lid caught on the blender rim.}
\label{fig:signal}
\end{figure}

\system{} analyzes how decisions in kitchen demonstrations shape task
outcomes under different physical conditions. It distills the embodied
knowledge people gain through practice into dense supervision for robots.
The resulting \signal{} lets the agent
assess how each decision contributed to the task goal, even when its
effects became apparent several steps later (\figref{signal}(a)).

\topic{Inferring the conditions for action.}People may vary the pace and
sequence of an operation yet consistently intervene when the same
physical condition arises. The VLM tracks how utensils, appliances, and objects
interact in a demonstration and interprets these interactions in
light of the task goal. Comparing the moments of intervention across
demonstrations reveals the cues that guide a demonstrator's decision.

\topic{Decisions and their physical effects.}In \figref{signal}(b), the
inner lip of an off-center lid catches on the blender rim. The robot
lifts the lid clear, recenters it, and lowers it again. The lip now
slides inside the rim, allowing the lid to seat evenly. By linking the decision to both its
prerequisites and its physical effects, the \signal{} lets the agent learn
when to act and how to assess the result from the same demonstration.

\topic{Transfer across embodiments.}Different movements can produce the
same physical effect~\cite{xirl,video2stl}. This gives human demonstrations
and robot experience a common basis for comparison. From a kitchen
demonstration, a robot learns which conditions it must establish and
preserve. It can then choose a viewpoint and a motion suited to its own
reach and dexterity.

\topic{From evaluation to learning.}A person can correct a placement error so
effectively that the final arrangement bears no trace of it. The
\signal{} assigns distinct feedback to the decision that introduced
the error and the intervention that restored progress. From the same
successful demonstration, the agent learns to anticipate the error and
to recover if it occurs.

\clearpage
\subsection{Agent self-improvement}
The same failure can arise from a misunderstood goal, a missed observation,
an infeasible plan, or imprecise execution. The \signal{} traces each
decision to its consequences so the agent can identify which capability
to improve.

\topic{Locating the decision.}The agent finds the earliest point at which
the state diverged from what a later step required and examines the evidence
available at that moment. Overlooking a visible change calls for better
observation. An agent that recognized the change yet followed a plan that
had become infeasible needs to revise its criteria for replanning.

\topic{Changing future behavior.}The agent incorporates this diagnosis
into its skills, memory, and use of tools. When an action obscures a
critical cue, the agent learns to inspect it before acting. When a decision
depends on an earlier event, the agent learns what to retain and when to
retrieve it. A skill can carry these decisions into new tasks.

\topic{Learning from recovery.}After an interruption, the agent identifies
which earlier achievements still hold, what to restore, and where to resume.
Recording the conditions under which a recovery worked lets the agent
reuse it at a different point in a new plan.

\subsection{Dense Signal self-improvement}
Every attempt also tests the supervision itself. The task goal remains
fixed as the system checks whether a step judged complete enables the next
step and whether the completed work meets the original requirement.

\topic{Finding overlooked conditions.}When two attempts receive equal
credit but only one allows the task to continue, their histories can
reveal a missing prerequisite or a premature judgment of completion.
The system revisits the corresponding moments in human demonstrations
and tests which differences affect the outcome during practice in
simulation.

\topic{Recognizing alternative solutions.}Different sequences can lead
to the same successful outcome. Comparing them reveals which steps
depend on one another. The \signal{} captures the dependencies that
successful solutions share, leaving the agent free to adapt the order
of independent steps to its own capabilities.

\topic{Revising the signal.}The system uses these findings to reassess
progress in human demonstrations. The revised \signal{} specifies the
state each step must establish and which subsequent steps require that
state to persist. The agent tests these criteria under new conditions.

\begin{figure}[!b]
\noindent\includegraphics[width=\linewidth]{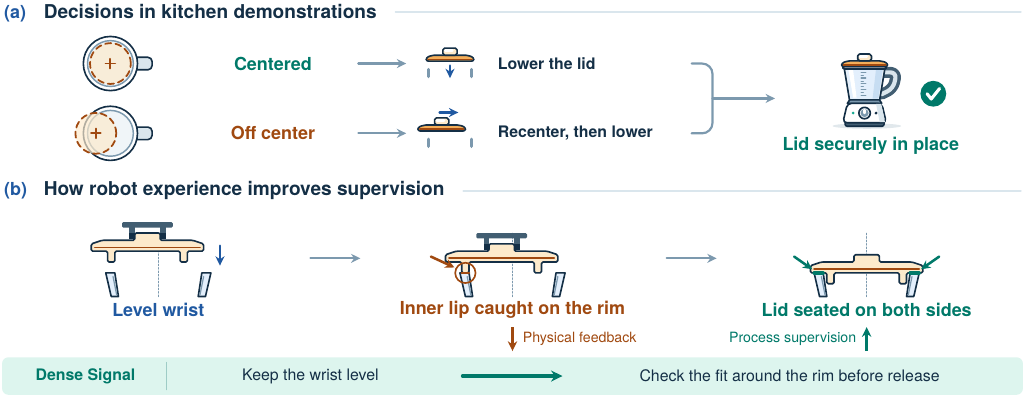}
\caption{\textbf{Learning when to release a blender lid.}
(a) Adjusting an off-center lid.
(b) The lid can catch even with a level wrist. The revised \signal{}
checks the fit around the rim.}
\label{fig:cover}
\end{figure}

\clearpage
\subsection{Bidirectional self-improvement}
In \system{}, human demonstrations teach the agent how to act.
The consequences of its actions, in turn, reveal which decisions in
those demonstrations matter for success. This two-way exchange is
especially valuable for learning how experts prevent errors.

\topic{How the agent improves the \signal{}.}As the agent applies
a new skill in more complex tasks, it can test whether the original
criteria for success capture what later steps require. In \figref{cover},
the robot can keep its wrist level even when the rim supports only
one side of the lid. A criterion based on how the lid sits on the
blender also applies when the robot changes its grasp. \system{}
incorporates such constraints into the \signal{}.

\topic{How the \signal{} guides agent learning.}The revised signal
traces the outcome of later steps to earlier decisions and identifies
where the agent can intervene. By comparing its own actions with human
demonstrations, the agent learns to recognize early signs of risk,
decide when to intervene, and adjust its plan before an error occurs.
BSI is recursive because each new skill expands the range of decisions
the agent can test, and their outcomes provide new evidence for
improving the \signal{}.

\section{Experiments}
We evaluate \system{} on all 50 RoboCasa365 tasks~\cite{robocasa}.
Our sole source of RoboCasa demonstrations is the unmodified
\href{https://github.com/robocasa-benchmark/leaderboard\#agentic-submissions}{\texttt{pretrain\_human300}}
release. During development, we refine the \signal{}, skills, prompts,
and tools through simulated practice on seen tasks in this collection.
The 16 unseen composite tasks are evaluated zero-shot, without task-specific
notes, prompts, tools, tuning, or practice rollouts.
Skills remain fixed during evaluation, and each episode starts with a fresh
session and empty notes.

\subsection{Results on RoboCasa365}
Our Agentic evaluation uses the \texttt{pretrain} kitchens of RoboCasa 1.0.1, with
one scored episode per task and seed (0--49). Each episode ends at
success or the task horizon. \system{} completes 2,429 of 2,500 episodes,
averaging \CasaScore\% success across tasks (Table~\ref{tab:results}).

\begingroup
\setlength{\intextsep}{10pt plus 1pt minus 1pt}
\begin{table}[!ht]
\vspace*{4pt}
\centering
\caption{\textbf{Task success rates of \system{} on \href{https://robocasa.ai/leaderboard}{RoboCasa365}.}}
\label{tab:results}
\small
\renewcommand{\arraystretch}{1.4}
\begin{tabularx}{\linewidth}{*{4}{>{\centering\arraybackslash}X}}
\toprule
\textbf{Atomic-Seen} & \textbf{Composite-Seen} &
\textbf{Composite-Unseen} & \textbf{Overall}\\
\midrule
\textbf{\AtomicScore\%} & \textbf{\SeenScore\%} & \textbf{\UnseenScore\%} & \textbf{\CasaScore\%}\\
\bottomrule
\end{tabularx}
\end{table}

\system{} succeeds in 885 of 900 episodes
across 18 seen atomic tasks, 776 of 800 across 16 seen composite tasks,
and 768 of 800 across 16 unseen composite tasks. Success rates
reach at least 90\% on all 50 tasks.

\subsection{Task execution in RoboCasa365}
The planner uses the task instruction, three 256 × 256 RGB views, and
robot proprioception from the Gym interface to generate actions and write
feedback controllers. At each capture, the harness computes camera extrinsics
using only the fixed mounting transforms and the observed robot poses.
The harness triangulates 3D points from corresponding pixels in two
synchronized views. The planner receives no depth maps, object poses, or
success signals from the simulator.

\clearpage
In \figref{trajectories}, starting the microwave is itself an atomic task.
When steaming vegetables or reheating a waffle, the robot must first
ensure that the food is inside and the door is closed.

\setlength{\intextsep}{0pt}
\begin{figure}[!hb]
\vspace*{18pt}
\noindent\includegraphics[width=\linewidth]{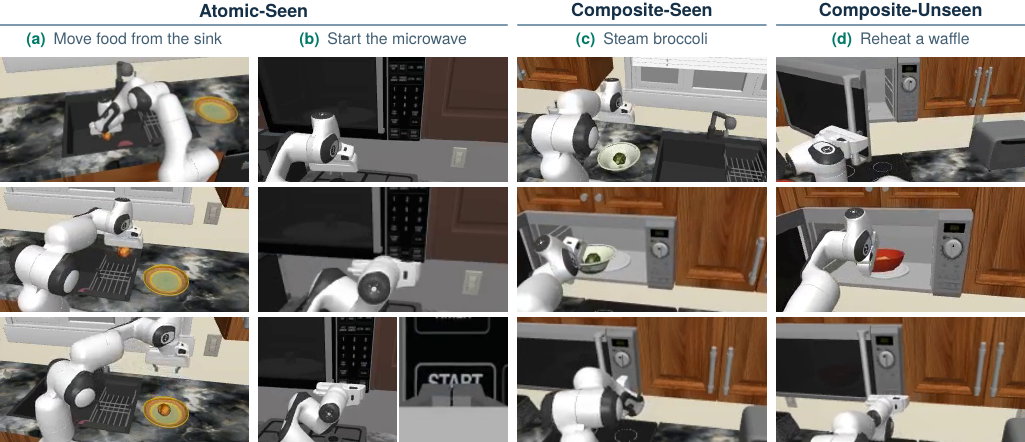}
\caption{\textbf{Skill composition in RoboCasa365.}
Each column follows one successful episode from top to bottom.
Steaming broccoli (c) combines the actions in (a) and (b).
The held-out task of reheating a waffle (d) also ends with (b).}
\label{fig:trajectories}
\end{figure}
\endgroup

\section{Related work}
\topic{Robot-use agents.}A robot-use agent (RUA) observes the effects of
its actions and decides how to continue. Code as Policies showed how
a language model could write a program that responds to sensor
readings~\cite{cap}. In recent work, the model itself takes part in
successive decisions as the task unfolds. An early evaluation of GPT-6
Astra by Zhang et al.~\cite{astradojo} illustrates the scope of this role.
Across 2,100 trials covering all 42 RoboDojo-Sim tasks~\cite{robodojo}, the model chose
motion targets through a fixed robot interface. Separate experiments
on object pickup documented instances in which Astra changed its
actions after a disturbance. On physical robots, Agent as Policy shows
how a coding agent can revise its control program as it observes the
consequences of earlier commands~\cite{agp}.

\begingroup
\setlength{\parskip}{11pt plus 1pt minus 1pt}
\topic{Robot interfaces and harnesses.}The harness connects a model
to a robot and determines which observations the model can request,
which actions it can issue, and how much history it sees. Following
the early evaluations of GPT-6 Astra on RoboDojo, JustRUA examined
how these choices affect the performance of the same model. The authors
varied the action interface, the information retained from past
interactions, and the geometry available to the agent. Providing scene
geometry yielded the largest gain in that study~\cite{justrua}.
Other work examines how to preserve an agent's
decisions when the robot changes. Show-Harness gives different robots
a common action vocabulary~\cite{showharness}. HexaShell provides a
shared set of tools for sensing, motion, and state inspection across
simulated and physical platforms~\cite{hexashell}.

\topic{Spatial reasoning and perception.}Reaching for an object requires
the agent to relate its location to the motions the robot can perform.
VIA lets the agent inspect points in an image and position a virtual
end effector in the scene~\cite{via}. Robo-Harness K1 makes geometric
measurements available on demand, so the agent can check a spatial
relation again after moving~\cite{k1}. World Action Agent lets it preview
a proposed motion and revise the plan before execution~\cite{waa}.
For a mobile robot, a change of stance can put the same object within
reach of a different arm. MobileRUA shows the reach of each arm in the
robot's view to guide both stance and arm selection~\cite{mobilerua}.
An object that falls outside the reach of both arms gives the agent
a reason to reposition the base before attempting a grasp.

\clearpage
\topic{Agentic control.}The timing of a decision determines which
evidence the agent can use. When lifting a cup, a controller can close
the gripper and check its grip locally. If the cup slips, the agent
may need to choose another grasp.
PyRUA-Lean lets a program perform checks and retries between model
calls~\cite{pyrua}. In a controlled comparison using the same tools,
URAI found that choosing the next tool after each observation improved
average success over planning all calls in advance~\cite{urai}. Harness
VLA delegates contact to a learned vision-language-action (VLA) policy
and lets the agent prepare the scene for another attempt~\cite{harnessvla}.
Across eight benchmarks, Lai et al.~\cite{agenticrobotics} show how
this division of work depends on the capabilities of both the reasoning
model and the controller.

\topic{Training robot-use agents.}Open-weight models allow researchers
to study how a model acquires the ability to operate a robot. Yuan et
al.~\cite{unirobotagent} use a common harness, \mbox{uni-robot-agent},
to compare different model families on the same tasks. Tang et
al.~\cite{pearrl} use reinforcement learning in simulation to train
a reasoning model to choose end-effector poses. They find that this
ability transfers to a physical dual-arm robot and to new instructions.
Fast-RUA targets the time between observation and action. The authors
delegate spatial calculations to perception tools and train the agent
on concise reasoning traces before reinforcement learning in simulation.
The resulting agent can issue tool calls in under a second~\cite{fastrua}.

\topic{Experience and skill acquisition.}Reusing experience involves
both preserving a procedure and learning when to apply it. Agent as
Policy reports that saving programs
shortens the time needed to repeat a physical task~\cite{agp}.
EmbodiedEvo tests whether a different agent can put that experience to
use. It gives the new agent procedures and accounts of past errors
collected in another scene, and reports gains even when the two agents
use different models~\cite{embodiedevo}. Experience can also teach an
agent when to invoke an existing skill. Harness VLA uses past attempts
to identify conditions in which a fixed policy is likely to work~\cite{harnessvla}.

\topic{Learning from human video.}The same stage of a task can look
different across demonstrations. Assembly101 records variations in the
order of assembly and the corrections people make. HA-ViD identifies
the participants, tools, and objects involved in industrial
operations~\cite{assembly101,havid}. XIRL learns to recognize corresponding
stages when different embodiments perform the same task~\cite{xirl}.
VIP learns a visual measure of distance to a goal from unlabeled human
video~\cite{vip}. Video2STL separates the order of events visible in a
demonstration from their precise timing and physical thresholds, which
it estimates from successful robot executions~\cite{video2stl}.

\endgroup
\topic{Process supervision.}The information a learner needs from an
evaluation depends on the decision it faces. To advance to the next
step, RoboStep checks visual evidence of completion before switching
the active reward function~\cite{robostep}. To compare attempts,
Robometer combines estimates of progress within each trajectory with
preferences between trajectories~\cite{robometer}. MEMENTO distinguishes
the feedback needed to select a program from the feedback needed to
improve it. A score determines which candidate to retain, while a
detailed assessment of its behavior guides the next edits~\cite{memento}.

\topic{Embodied self-improvement.}As a robot improves, its experience
can change both the practice it needs and the criteria used to guide
that practice. EmbodiRSI directs expert demonstrations and corrective
practice toward situations where the policy needs help~\cite{embodirsi}.
RoboCoEvo revises recovery programs as the policy learns from the
trajectories they generate~\cite{robocoevo}. Eureka searches over
reward functions written in code~\cite{eureka}, and Huang et
al.~\cite{coevolution} adapt rewards to a policy as it learns. REVOLVE
uses physical corrections to improve the policy and records of
misjudgments to improve the supervising agent~\cite{revolve}.
\system{} extends this idea to the generation of process supervision
from human video. Every new skill gives the robot an opportunity to
test the conditions it inferred from demonstrations. The consequences
of its actions can reveal an event the system overlooked or a condition
that must hold longer than anticipated. The revised \signal{} then guides
the agent as it learns the next skill.

\clearpage
\section{Conclusion}
Kitchen expertise extends from carrying out a task to recognizing
when it needs to change. \system{} makes both aspects of that expertise
available to a robot. The Dense Signal ties decisions to the conditions
that justified them and the results that followed. A robot can learn
from the many judgments behind a successful operation, including the
ones that brought it back on course.

The long-term value of a new skill includes what it enables the robot
to discover. As the agent takes on more of the work, its own actions
reveal which decisions deserve closer attention and what counts as
progress. Through BSI, robots can
contribute to the very body of experience from which they learn.

\clearpage
\begingroup
\small
\bibliographystyle{unsrtnat}
\bibliography{references}
\endgroup
\end{document}